# Automating a Systematic Review of Large Language Models in Ophthalmology Using LLM Agents

Ethan F. Wei
*High School Student*
*Department of Biomedical Informatics and Data Science, School of Medicine*
*Yale University*
New Haven, CT, United States of America
*PA Leadership Charter School*
West Chester, PA, United States of America
efwpzh@gmail.com

Hyunjae Kim
*Department of Biomedical Informatics and Data Science, School of Medicine*
*Yale University*
New Haven, CT, United States of America
hyunjae.kim@yale.edu

Qingyu Chen
*Department of Biomedical Informatics and Data Science, School of Medicine*
*Yale University*
New Haven, CT, United States of America
qingyu.chen@yale.edu

***Abstract*—Large language models (LLMs) present an approach to automate systematic reviews of literature by taking away the burden of manually screening papers and extracting data. Despite their potential, there are several key limitations regarding their accuracy in screening papers and extracting key pieces of data from the full texts of papers. We use two base models (Qwen3-8B and GPT-5) and two agentic systems (one utilizing multi-agent debate to screen papers for relevance, and one utilizing an auxiliary agent to evaluate pieces of evidence extracted from a paper) in order to automate the process of a systematic review, applying it to a systematic review of LLM research and applications in ophthalmology with existing human annotations. We find that this agentic system provides major improvements in performance: the F1 score in screening increases from zero-shot performance from 0.817 to 0.888 for a Qwen-based agent, and from 0.865 to 0.921 for a GPT-based agent. In addition, the accuracy of extraction increases from 0.733 to 0.814 alongside it. Through these evaluations, we demonstrate the capability of LLMs in these tasks and the improved reliability of agentic methods over base models on these tasks.**

## I. Introduction

The process of creating a systematic review of existing literature in a domain is long and time-consuming. Thousands of papers must be screened and dozens or hundreds must be reviewed in full for key pieces of information likely scattered throughout the texts, each one with differing structure and content, covering vastly different subjects. For instance, the body of research relating to the usage of large language models (LLMs) within ophthalmology has steadily grown over the past several years, with hundreds of papers applying or developing LLMs specifically for ophthalmology [1]. In 2026, Kim *et al.* created a systematic review dedicated to detailing the body of literature, in which they automatically searched for papers meeting a custom Boolean search query but had to manually screen each of thousands of titles and abstracts to determine the relevance of each to the body of literature, to manually read through hundreds of full texts to extract key details (such as model used, sample size, evaluation depth) as required, and to aggregate these details into tables, figures and eventually a final report. It requires vast amounts of time and effort to screen every new paper which comes up in a wide variety of journals and conferences for relevance to a specific topic (e.g. LLMs in ophthalmology), to extract each key piece of relevant information crucial to evaluating the body of work as a whole, and to evaluate the body as a whole based on aggregated, synthesized data (Fig. 1).

One possible approach to improve this process of reviewing papers is to use an AI-based approach to read through, screen, analyze and synthesize these papers. LLMs have been used to partially or fully automate the literature review process [2], [3], [4], [5], [6], [7], but previous approaches largely did not utilize full annotations and extractions made in a real review process to evaluate their approaches. In addition, they largely neither tested more modern, agentic methods or more modern models. They did not compare open-weight and commercial models, and previous literature largely focused on applying existing zero-shot models with less emphasis on evaluation and on method development.

As such, we utilize key insights and data gathered from the actual review process to develop a superior, novel approach to the automated systematic review, one which is capable of reliably automating much of the review process. We examine each step of the extensive literature review process, determine the efficacy of LLMs (both open-weight and commercial models) and agents at each step, discuss the challenges found in utilizing these methods in practice, and ultimately create an improved agentic framework for assisting manual review, using the review of LLMs and ophthalmology as a case study. We find substantial improvements in performance in both paper screening and data extraction when utilizing agentic methods, with overall F1 in screening increasing from 0.817 to 0.888 for Qwen3-8B and 0.865 to 0.921 in GPT-5 and overall accuracy in data extraction increasing from 0.733 to 0.814 in Qwen3-8B and 0.852 to 0.865 in GPT-5.

This study is supported by the National Institutes of Health (NIH) National Library of Medicine (NLM) under Award Number R01LM014604.

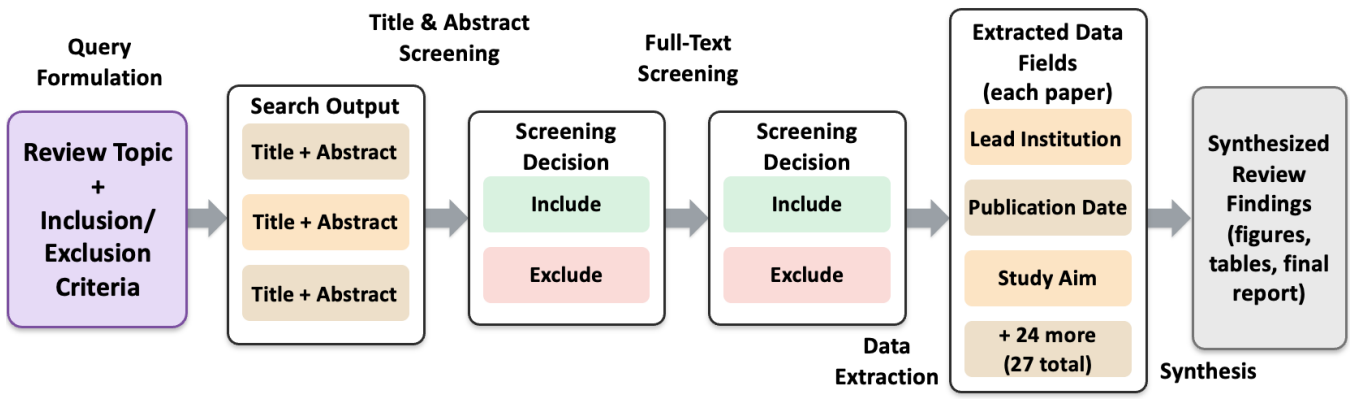

Fig. 1. The full systematic review process pipeline, from left to right: (1) query formulation, using inclusion and exclusion criteria to generate a search query, (2) title and abstract screening, using each title/abstract from the search to screen papers for relevance, (3) full-text screening, using the full texts of papers to screen them for relevance, (4) data extraction, using the full texts to extract relevant data points of papers, (5) synthesis, using this data to synthesize a final review.

## II. Experimental settings

### *A. Models*

For the tasks of data extraction and paper screening, the models used in our experiments are Alibaba’s Qwen3-8B (an open-weight model representative) and OpenAI’s GPT-5 (a frontier commercial model representative), which are evaluated both zero-shot as well as in an agentic system. For usage in multi-agent debate in paper screening, Meta’s Llama 3.1-8B is also utilized as one of the reviewers. These models are widely adopted and we followed the established protocols for inference and comparison [8], [9].

### *B. Datasets*

The datasets used are as follows:

For title and abstract screening, a dataset of 1041 title-abstract pairs, taken from the original review, which were extracted from search results from PubMed, Scopus and Embase, each labeled as either “include” or “exclude” based on the listed exclusion criteria was used.

For data extraction, a dataset of 91 included papers, with each of 27 data fields extracted, is used as the gold standard for each data field. This is reduced to a dataset of 33 included papers on PubMed Central in order to standardize paper format and to allow for full texts to be represented accurately and completely in the form of an XML file, in addition to their title, abstract, and certain characteristics used during synthesis, rather than a non-standardized PDF format largely prone to parsing errors, unexpected whitespace or the lack thereof and differing versions. Each of these 27 data fields has a name (e.g. Base model used, study aim, publication date) and a task prompt (e.g. “Is the evaluation data available? Yes/No”) which is given from [1].

## III. Methods

The systematic review process involves query formulation, title and abstract screening, full-text screening, extraction of key data fields, and synthesis of results. Below are our methods for automating several steps and simulating the real review process as well as the results in detail, both using zero-shot models and agentic frameworks.

### *A. Query formulation*

Query formulation, the process of creating a Boolean search query to a database such as PubMed based on a review topic and inclusion/exclusion criteria, is able to be done by LLMs. However, since we did not have the ground truth as to whether each result was relevant or not, the only way we were able to evaluate LLMs’ ability to formulate a query is to determine whether it successfully meets exclusion criteria qualitatively. In this regard, Qwen3-8B, an open-weight base model, was able to generate a query that successfully utilized Boolean logic to implement exclusion criteria, though it had to be modified due to changes in syntax since its knowledge cutoff.

### *B. Title and abstract screening*

Each title-abstract pair from the results of the review process was given to the model alongside the relevant exclusion criteria, that is, (1) the main focus must be on LLMs (not multimodal models with non-language backbones, or vision-only models), (2) the main focus must be on human ophthalmology, and (3) the paper must be a primary research article (no conference abstracts, proceedings, reviews, meta-analyses, etc.). Each model is asked to label each title-abstract pair as “include” or “exclude” based on whether it meets the exclusion criteria. A multi-agent debate system is also tested on this task, where one adjudicator agent orchestrates debate between two reviewer agents and decides whether the paper is relevant or not based on their inputs (Fig. 2). For a GPT-based agent, GPT-5 was used both as the adjudicator and as one reviewer with the other reviewer being Qwen3-8B in order to simulate adjudicating disagreements between two different reviewers similar to the true review process. For a Qwen-based agent, Qwen3-8B was used both as the adjudicator and as one reviewer with the other reviewer being Llama 3.1-8B in order to simulate the differing perspectives of multiple reviewers in practice.

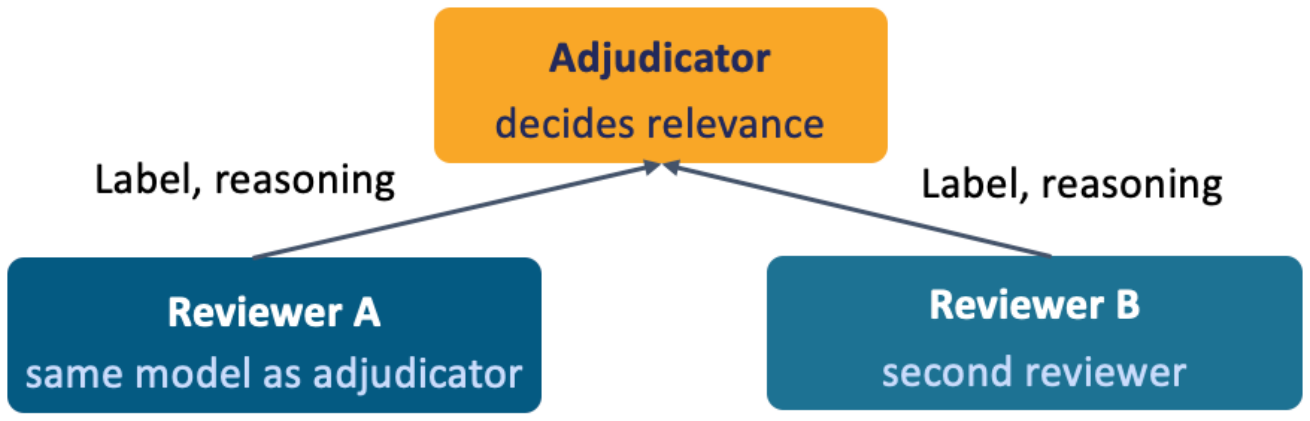

Fig. 2. Multi-agent debate system for screening: an adjudicator agent calls upon two reviewer agents to decide whether to include or exclude the paper based on a title and abstract, and gives a final answer when considering their reasoning.

### *C. Data extraction*

Each of the 33 papers available on PubMed Central (PMC) were extracted as XML files via the National Institute of Health’s Entrez API and given to the model, alongside the name of the data field to be extracted and the instructions to do so as specified in the paper (Table I). This was to give each model a standardized format for full texts, including structure and metadata, rather than relying on widely varying formats across different journals and PDFs. Each of the 27 data fields extracted in the original review were extracted from these 33 papers to give a direct comparison between the model’s extracted labels and human reviewers’ original labels, with the task instructions given to the models as prompts (Table I). The 891 outputs generated by each model were manually compared with the corresponding annotation done by a team of 13 reviewers in the original review and determined to be either equivalent to the original annotation or incorrect. These base models tended to hallucinate and to assign irrelevant pieces of data to data fields, so we used an evidence-based agentic system with each model to ensure each annotation was grounded in the text of the paper, which works as follows: An extraction agent is given the full text and the data field to collect, and tasked with extracting potentially relevant evidence (snippets of text from the original paper) towards that specific data field. It delegates the process of the interpretation of evidence towards an evaluation agent, with the extraction agent synthesizing its output to give a final answer (Fig. 3). The extraction and evaluation agents were evaluated with both GPT-5 and Qwen3-8B. Results were measured based on accuracy (the proportion of model responses deemed as equivalent to the original annotation).

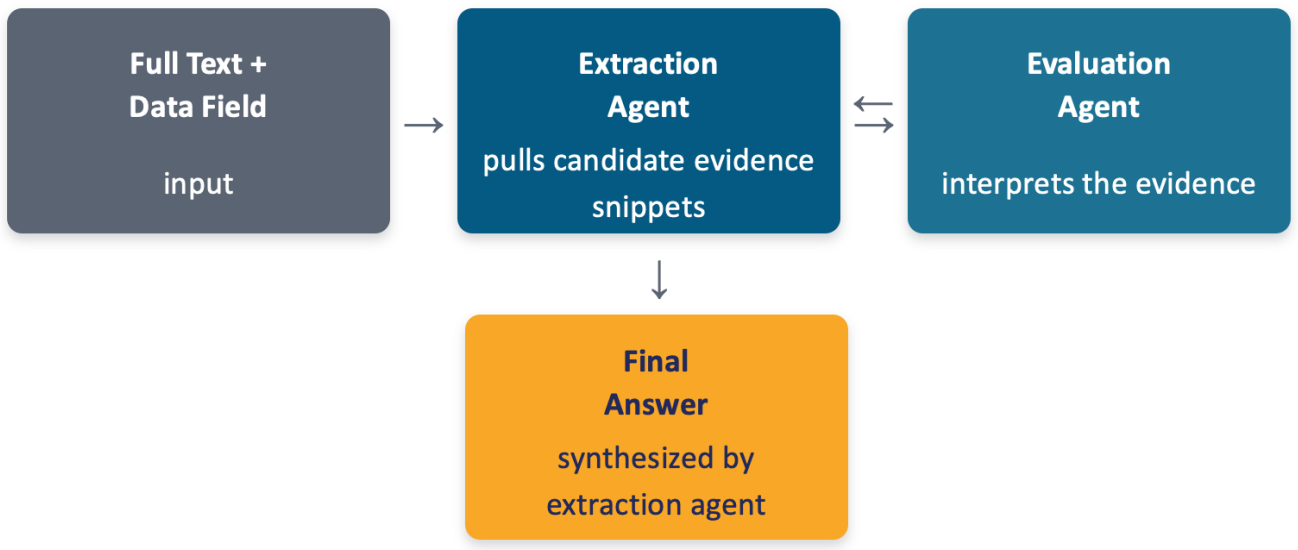

Fig. 3. Workflow of multi-agent system for data extraction: extraction agent, taking in a full text, extracting evidence, passing it to an evaluator agent, and giving a final answer based on the evaluation agent’s interpretations.

## IV. ANALYSIS OF RESULTS

For title and abstract screening, we see a vast improvement by using agentic methods (Table II) in both precision and recall. The Qwen model benefited the most from agentic procedure, with an improvement in F1 from 0.817 to 0.888.

For data extraction, GPT-5 has substantially better performance than Qwen3-8B (Fig. 4), and both see an improvement by implementing data extraction through our multi-agent procedure (Table III). This indicates that these methods allow for more reliable data extraction in the context of papers relating to LLMs in ophthalmology, which may generalize to extracting papers in systematic reviews in general. As a whole, this indicates that similar agentic methods have the potential to improve the automation of the review process in general when applied to both open-weight and commercial models.

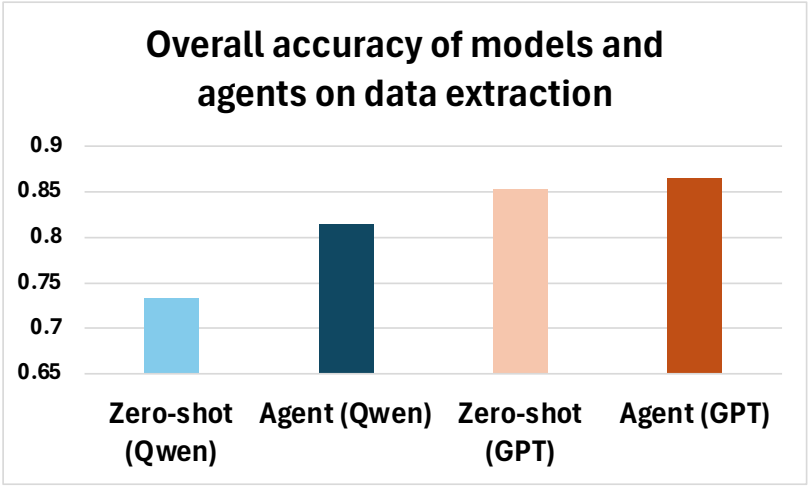

Fig. 4. Performance of models and agents on data extraction, as measured by overall accuracy (proportion of all data fields in which the model returned an answer identical to or equivalent to the human annotation)

GPT-5 was accessed through the Microsoft Azure OpenAI API, Qwen3-8B inference was done locally, and all models were used with temperature 0 to ensure deterministic responses. Agents were implemented using Pydantic, with similar prompts to zero-shot models with additional instructions for agentic usage (Table IV).

For certain fields, the PMC full text did not always contain and explicitly state the correct answer. Occasionally, supplemental materials are required in order to extract key pieces of information from a paper. This is an important consideration when using an automated process in practice, as papers may have different versions and supplemental materials may be required to obtain relevant information.

Drops in performance on certain fields when using agents in data extraction largely occurred in fields with sparser labels, those where most papers had the value “N/A”, as agents having to think through the entire extraction process tended to make inferences about details that were not directly available in the papers, as was observed through the agent logs. This indicates that the way to maximize performance in practice is to either indicate that “not available/applicable” is a likely option or to avoid using agent calls on fields that can be inferred as “not applicable”. Fields requiring deeper reasoning over the paper as a whole or requiring supplemental material may have to be generally checked by manual reviewers in practice.

## V. CONCLUSION

We were able to automate two essential steps of the literature review process, with the models able to autonomously screen titles and abstracts and extract data from full texts of papers. This indicates potential usage for researchers working with large bases of literature to review, and may allow for the review process to be conducted semi-automatically for both new reviews and for updating existing literature reviews. Despite this, there are still some limitations. Data extraction was only evaluated on a set of 33 papers in XML format available on PubMed Central. Differences in article structures, access to full text and supplemental materials, and journal formatting may still necessitate human intervention to access papers and in some cases to extract their data fields manually. Future research could focus more on evaluating final reports generated using state-of-the-art agentic deep research methods. It could compare the actual burden of effort and time reduced or increased by relying on automated methods, and it could allow LLMs more creative freedom over the tasks: for instance, deciding which fields are necessary to extract, deciding the inclusion and exclusion criteria, and which measures must be put into figures and final reports. Further research could also focus on how to best deal with the heterogeneity of PDFs and other full texts, or how to create the most cost and time-effective semi-automated review process given limited resources. Through these approaches, as well as the development of better models in the future, there are still many ways in which the review process can be further automated and further improved.

TABLE I. DATA EXTRACTION TASKS AND PROMPTS USED FOR EACH FULL TEXT

| Task name | Task prompt |
| --- | --- |
| Lead Institution | List the institution of either the first author or the corresponding author (you may include multiple if applicable). |
| Country of Lead Institution | Identify the country of the institution listed under “Lead Institution.” Use the country where the institution is physically located. If multiple lead institutions are provided, list all corresponding countries. |
| Publication Venue | Specify the publication venue, such as the journal name, conference name, or preprint server. Use the official full name of the venue when available (e.g., Nature Medicine, JAMA Ophthalmology, arXiv). |
| Date of Publication | Record the publication date of the study, using year and month only (YYYY-MM). For journal articles, follow the official publication month provided by the venue (either online publication month or issue month). For preprints, use the posted month. |
| Study Aim | (1) Application: Evaluating existing models on ophthalmology tasks or applying a general LLM to ophthalmology without proposing a new model (2) Methodological contribution: Introducing a new ophthalmology-specific model, architecture, a new training strategy, alignment method, or adaptation technique, etc. |
| Subspecialty | Specify the ophthalmic subspecialty addressed by the study (e.g., retina, glaucoma, cornea, oculoplastics, neuro-ophthalmology). |
| Input Modality | Indicate the type(s) of input data used by the model. Options: (1) Text-only (2) Multimodal |
| Model adaptation | Indicate the model adaptation applied in the study: (1) Pre-training (from scratch), (2) Pre-training (continuous), (3) Instruction tuning, (4) Task-specific fine-tuning, (5) Preference alignment, and (6) Training-free. |
| Base LLM | Underlying language model used (e.g., Llama 3, GPT-4) |
| Number of Parameters | Total model size, typically reported in billions (e.g., 7B, 34B, 70B). |
| Vision Encoder | Image encoder used (e.g., BLIP, ViT-L/14, SigLIP). |
| Task category | Indicate the evaluation tasks addressed in the study (e.g., Diagnosis, Screening, Prognosis or risk prediction, Treatment planning or recommendation, Triage, Clinical documentation, Counseling or patient communication, Patient education, Administrative support). |
| Evaluation depth | Indicate the highest level of evaluation rigor employed, such as benchmark evaluation, expert review, retrospective clinical validation, prospective pilot testing, or clinical trial. |
| Dataset names | List the names of datasets used for evaluation. Use official dataset names when available. |
| Sample size | Report the number of samples used for evaluation (e.g., number of questions, images, cases, or patients). If multiple datasets are used, list sample sizes separately. |
| Metrics | List all evaluation metrics reported in the study (e.g., accuracy, AUROC, F1 score, ROUGE, expert rating scales). |
| Comparators | Specify the baseline or comparator models used for performance comparison (e.g., GPT3.5, human experts, prior state-of-the-art models). |
| Statistical Validation | Indicate whether statistical analyses were conducted to support comparisons. Yes or No. |
| Model status | Classify the model availability into one of the following categories: (1) API-only (model accessible only through a hosted API, with no released weights), (2) Open-weight (model weights are publicly released for download and local use), or (3) Not available (model is neither accessible via API nor released). |
| Model license | Specify the license under which the model is released (e.g., Apache 2.0, MIT). |
| Evaluation data availability | Specify whether the evaluation data is publicly available. Yes or No. |
| Evaluation code availability | Specify whether the evaluation code is publicly available. Yes or No. |
| Training data availability | Specify whether the training data is publicly available. Yes or No. |
| Training code availability | Specify whether the training code is publicly available. Yes or No. |
| Compute environment | Describe the reported compute environment, including hardware type if available (e.g., GPU model, number of GPUs, cloud or institutional cluster). |
| Training duration | Report the total training or fine-tuning time (e.g., hours or days). |
| Total GPU-hours | Record the total GPU-hours consumed if explicitly stated or directly inferable from the reported information. |

TABLE II. PERFORMANCE OF MODELS ON TITLE-ABSTRACT SCREENING (BASELINES ARE ZERO-SHOT, PROPOSED APPROACHES ARE AGENT)

| Metric | Model | | | |
| --- | --- | --- | --- | --- |
| | ***Zero-shot (Qwen)*** | ***Agent (Qwen)*** | ***Zero-shot (GPT)*** | ***Agent (GPT)*** |
| Precision | 0.774 | 0.883 | **0.952** | 0.946 |
| Recall | 0.866 | 0.891 | 0.794 | **0.897** |
| F1 score | 0.817 | 0.888 | 0.865 | **0.921** |

TABLE III. ACCURACY OF MODELS ON EXTRACTING ALL DATA FIELDS (BASELINES ARE ZERO-SHOT, PROPOSED APPROACHES ARE AGENT)

| Task | Model | | | |
| --- | --- | --- | --- | --- |
| | ***Zero-shot (Qwen)*** | ***Agent (Qwen)*** | ***Zero-shot (GPT)*** | ***Agent (GPT)*** |
| **Average of all fields** | 0.733 | 0.814 | 0.852 | **0.865** |
| Lead Institution | 0.727 | 0.967 | **0.968** | 0.909 |
| Country of Lead Institution | 0.879 | 0.935 | 0.935 | **0.939** |
| Publication Venue | 0.970 | **1.000** | **1.000** | **1.000** |
| Date of Publication | **0.636** | 0.600 | **0.636** | **0.636** |
| Study Aim | 0.879 | 0.900 | 0.917 | **1.000** |
| Subspecialty | 0.606 | 0.640 | 0.688 | **0.818** |
| Input Modality | 0.939 | 0.968 | **1.000** | **1.000** |
| Model Adaptation | 0.758 | 0.767 | **0.939** | **0.939** |
| Base LLM | 0.545 | 0.742 | **0.848** | 0.636 |
| Number of Parameters | 0.758 | 0.828 | **0.879** | **0.879** |
| Vision Encoder | 0.758 | 0.933 | **0.970** | **0.970** |
| Task Category | 0.531 | 0.500 | **0.606** | 0.563 |
| Evaluation depth | 0.313 | 0.581 | **0.750** | **0.750** |
| Dataset names | 0.419 | **0.778** | 0.636 | 0.656 |
| Sample size | 0.636 | 0.710 | **0.788** | 0.750 |
| Metrics used | 0.636 | 0.897 | 0.818 | **0.939** |
| Comparators | 0.469 | **0.679** | 0.515 | 0.576 |
| Statistical validation (Yes/no) | 0.938 | 0.781 | **0.939** | 0.909 |
| Model status | 0.697 | 0.781 | **0.939** | 0.879 |

| Task | Model | | | |
| --- | --- | --- | --- | --- |
| | ***Zero-shot (Qwen)*** | ***Agent (Qwen)*** | ***Zero-shot (GPT)*** | ***Agent (GPT)*** |
| Model license | 0.121 | 0.781 | 0.606 | **1.000** |
| Evaluation data availability (Yes/no) | 0.636 | 0.567 | **0.727** | 0.697 |
| Evaluation code availability (Yes/no) | 0.970 | **1.000** | **1.000** | **1.000** |
| Training data availability (Yes/no) | **1.000** | 0.969 | **1.000** | **1.000** |
| Training code availability (Yes/no) | 0.970 | 0.906 | **1.000** | **1.000** |
| Compute environment | **1.000** | 0.935 | **1.000** | **1.000** |
| Training duration | **0.970** | 0.906 | **0.970** | **0.970** |
| Total GPU-hours | **1.000** | 0.833 | 0.939 | 0.909 |

TABLE IV. PROMPTS FOR ALL TASKS (SCREENING AND EXTRACTION, ZERO-SHOT AND USING AGENTIC METHODS)

| Task | Prompt |
| --- | --- |
| Screening (all) | You are a helpful research assistant. Your job is to screen title-abstract pairs for relevance towards a systematic literature review of Large Language Models in ophthalmology. You must determine:<br>(1) does the study primarily focus on Large Language Models (not multimodal models with a non-LLM backbone, or vision-only models)?<br>(2) does the study primarily develop, evaluate, or utilize LLMs for human, non-veterinary ophthalmology-related applications (the LLM must be a central component, either the main target of the evaluation or core methodological development, not just a baseline for evaluation)?<br>(3) is the study a primary research article (not reviews, editorials, meta-analyses, study protocols, etc.)?<br>If all conditions are met, your final answer will be "include", and otherwise your final answer will be "exclude". If no abstract is available, your answer will be "exclude". |
| Screening (zero-shot) | Only respond with your final answer.<br>Title: {title}<br>Abstract: {abstract} |
| Adjudicator agent (screening) | Your job is to orchestrate and adjudicate between two reviewing agents, who will screen the papers, debate, and either come to a consensus or require your adjudication. Call "call_reviewer_one" and "call_reviewer_two" to give them a title and abstract and to follow up on any of their reasoning. Respond with your final answer in <answer> tags. |
| Reviewer agent (screening) | Respond with your final answer as well as the reasoning for doing so, but be concise. Answer any further comments and questions from the adjudicator in subsequent messages. |
| Extraction (all) | You are a helpful research assistant. Your task, as a part of a systematic review of the literature regarding the usage of Large Language Models (LLMs) in ophthalmology, is to extract key pieces of data from a paper.<br>Data field to extract: {name of field}<br>Instruction for field: {field instruction}<br>Paper: {full text (XML) of paper} |
| Extraction (zero-shot) | The full paper (an XML file extracted from PubMed Central) as well as your task (the piece of data you must collect) will be provided. Respond only with your final answer. |
| Extraction agent (extraction) | The full paper (an XML file extracted from PubMed Central) as well as your task (the piece of data you must collect) will be provided. To call an agent to evaluate a piece of evidence, you may use the call_evaluator function, which will return an interpretation as well as reasoning. Make sure to include both the piece of evidence and the data field to extract in your prompt to the evaluator agent. Respond with your final answer (ONLY the value of the data field to extract, for instance "Journal of Internet Medical Research" or "GPT-4") in <answer> tags. |
| Evaluation agent (extraction) | You are a helpful research assistant. Your task, as a part of a systematic review of the literature regarding the usage of Large Language Models (LLMs) in ophthalmology, is to extract key pieces of data from a paper. You will be given candidate pieces of evidence relating to the field to be collected to evaluate for relevance and to interpret. Respond with your interpretation in <interpretation> tags. |

# REFERENCES

[1] H. Kim, *et al*., “How far have large language models advanced in ophthalmology? A systematic review of their development, evaluation, and Readiness for clinical use.” Research Square, 10 Feb. 2026, [Online]. Available: https://www.researchsquare.com/article/rs-8819770/v1

[2] S. Wang, H. Scells, B. Koopman, and G. Zuccon, “Can ChatGPT write a good boolean query for systematic review literature search?” Proceedings of the 46th International ACM SIGIR Conference on Research and Development in Information Retrieval, 18 July 2023, pp. 1426–1436, DOI:10.1145/3539618.3591703.

[3] H. Chen, *et al*., “Can large language models fully automate or partially assist paper selection in systematic reviews?” British Journal of Ophthalmology, vol. 109, no. 8, 15 Jan. 2025, pp. 962–966, DOI:10.1136/bjo-2024-326254.

[4] S. F. Chen, *et al*., “LLM-assisted systematic review of large language models in clinical medicine.” Nature Medicine, vol. 32, no. 3, Mar. 2026, pp. 1152–1159, https://doi.org/10.1038/s41591-026-04229-5.

[5] F. M. Delgado-Chaves, *et al*., “Transforming literature screening: the emerging role of large language models in systematic reviews.” Proceedings of the National Academy of Sciences, vol. 122, no. 2, 6 Jan. 2025, DOI:10.1073/pnas.2411962122.

[6] D. Scherbakov, N. Hubig, V. Jansari, A. Bakumenko, and L. A. Lenert, “The emergence of large language models as tools in literature reviews: a large language model-assisted systematic review.” Journal of the American Medical Informatics Association, vol. 32, no. 6, 7 May 2025, pp. 1071–1086, DOI:10.1093/jamia/ocaf063.

[7] Z. Wang, *et al*., “Accelerating clinical evidence synthesis with large language models.” Npj Digital Medicine, vol. 8, no. 1, 8 Aug. 2025, DOI:10.1038/s41746-025-01840-7.

[8] Q. Chen, Y. Hu, X. Peng, Q. Xie, Q. Jin, A. Gilson, M. B. Singer, X. Ai, P. T. Lai, Z. Wang, and V. K. Keloth, Benchmarking large language models for biomedical natural language processing applications and recommendations. Nature communications, vol. 16, no. 1, 2025, pp. 3280.

[9] C. Wu, P. Qiu, J. Liu, H. Gu, N. Li, Y. Zhang, Y. Wang, and W. Xie, Towards evaluating and building versatile large language models for medicine. npj Digital Medicine, vol. 8, no. 1, 2025, pp. 58